\documentclass[letterpaper]{article} 
\usepackage{aaai2027}  
\usepackage[hyphens]{url}  
\usepackage{graphicx} 
\usepackage{natbib}  
\usepackage{caption} 
\usepackage{algorithm}
\usepackage{algorithmic}
\usepackage{amsmath,amssymb}
\usepackage{multirow}
\usepackage{import}
\usepackage{newfloat}
\usepackage{listings}
\DeclareCaptionStyle{ruled}{labelfont=normalfont,labelsep=colon,strut=off} 
\floatstyle{ruled}
\newfloat{listing}{tb}{lst}{}
\floatname{listing}{Listing}

\usepackage{booktabs}
\usepackage{makecell}
\usepackage{fvextra}
\usepackage{hyperref}
\hypersetup{
    colorlinks=true,
    linkcolor=blue,
    citecolor=black,
    urlcolor=black
}
\usepackage[nameinlink]{cleveref}
\usepackage{subfiles}

\title{TRACE: Training-Free Visual Anomaly Detection and Root-Cause Explanation for Multivariate Time Series}
\author{
    Shashank Mishra\textsuperscript{\rm 1}\corresponding,
    Anasuya Chattopadhyay\textsuperscript{\rm 1},
    Hans Schotten\textsuperscript{\rm 1,\rm 2},
    Didier Stricker\textsuperscript{\rm 1,\rm 2},
    Jason Rambach\textsuperscript{\rm 1}
}
\affiliations{
    \textsuperscript{\rm 1}German Research Center for Artificial Intelligence (DFKI), Kaiserslautern, Germany\\
    \textsuperscript{\rm 2}RPTU Kaiserslautern-Landau, Germany\\
    \{shashank.mishra, anasuya.chattopadhyay, hans.schotten, didier.stricker, jason.rambach\}@dfki.de
}

\begin{document}

\maketitle

\begin{abstract}
Multivariate time-series anomaly detection requires identifying not just unusual temporal patterns but deviations in the relationships among variables. Existing visual foundation-model approaches process variables independently or rely on fixed channel-wise renderings that obscure this joint structure; moreover, they focus predominantly on detection and offer limited support for explaining which variables are responsible for an alarm. We present TRACE, a training-free framework for multivariate time-series anomaly detection and root-cause explanation. TRACE introduces a dependency-aware trajectory rendering, a window-level adaptation of parallel coordinates: each timestep becomes one trace across variables ordered by their dependencies, so a window's joint states and cross-variable structure become a single image. A frozen vision encoder compares these renderings with normal reference patterns, enabling anomaly detection from normal reference data at inference, without task-specific training or encoder adaptation. Because the joint rendering that exposes cross-variable anomalies reduces per-variable spatial separability, TRACE decouples detection from explanation: it contrasts an anomalous window with its nearest normal reference and supplies visual and variable-wise deviation evidence to a frozen vision-language model for ranking likely responsible variables. On TSB-AD-M, TRACE achieves 0.436 VUS-PR, the best reported performance among multimodal methods, and delivers root-cause identification on SWaT and MSDS competitive with methods trained on those systems. These results indicate that, given the right rendering, frozen vision and vision-language models already suffice for accurate anomaly detection and actionable root-cause explanation.
\end{abstract}
\begin{links}
    \link{Code}{https://github.com/dfki-av/TRACE}
\end{links}

\section{Introduction}

In multivariate monitoring systems, an anomaly alarm is useful only when it is both accurate and actionable. When an alarm goes off in a water treatment plant, an operator faces two questions in immediate succession: is this a real anomaly, and which of the interacting sensors or actuators is responsible? An accurate alarm without an answer to the second question still leaves the operator searching manually through correlated signals under time pressure, coupling \emph{detection} and \emph{root-cause explanation} in practice even though the two are rarely addressed by a single framework.

Multivariate anomalies make this coupling difficult because the most consequential deviations are often \emph{relational}, i.e., no variable looks anomalous in isolation, and only the joint behavior across variables deviates from normality. Channel-wise detectors are structurally limited on such anomalies, and although dedicated time-series methods have advanced considerably~\cite{schmidl2022anomaly,xu2022anomalytransformer,tuli2022tranad},
they are typically trained per dataset, and recent benchmark studies show that their rankings are unstable across domains~\cite{liu2024tsbad}.

\begin{figure}[t]
    \centering
    \includegraphics[width=\columnwidth]{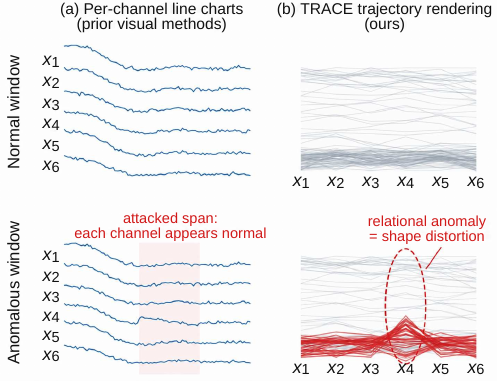}
    \caption{A relational anomaly, invisible channel-by-channel,
    becomes visible geometry under TRACE.
    (a)~Per-channel line charts: every channel appears normal during the attack (shaded) because only the cross-variable relationship deviates. (b)~TRACE renders each timestep as one trace across shared variable positions; the attack breaks the coherent trace bundle. Red highlighting of attacked timesteps is illustrative; the encoder receives the unlabeled rendering.}
    \label{fig:teaser}
\end{figure}

This has motivated a shift toward foundation-model approaches, and in particular \emph{visual} ones that render time series as images for large pre-trained vision encoders~\cite{vlm4ts2026,mllm4ts2025}. A suitable visual rendering can transform cross-variable dependencies into trace geometry that pretrained vision encoders can compare. Existing visual methods, however, render each variable as a separate line chart or stack per-channel plots into grids; they do not explicitly represent cross-variable trajectories as a joint geometric object, making relational deviations hard to preserve for frozen encoders. Moreover, the strongest multivariate visual method requires fine-tuning a multimodal model~\cite{mllm4ts2025}, and none explains \emph{which} variables responsible for an alarm.

We present \textbf{TRACE}, a training-free framework for multivariate time-series anomaly detection and root-cause explanation. TRACE introduces a \emph{dependency-aware trajectory rendering}: every timestep of a multivariate window forms one trace across variable axes ordered by their dependencies, adapting parallel coordinates to a window-level representation for frozen vision encoders. The joint states visited during the window and the dependencies among variables thus become the geometry of a trace bundle, and relational anomalies appear as visible shape distortions (Figure~\ref{fig:teaser}). A frozen vision encoder~\cite{radford2021clip} compares these renderings with renderings of normal behavior, detecting anomalies at inference from normal reference data alone, without task-specific training or encoder adaptation.

Our analysis reveals a detection-attribution trade-off: the joint rendering that exposes cross-variable anomalies can reduce the per-variable separability needed for direct attribution. TRACE therefore decouples explanation from detection: it contrasts a flagged window with its nearest normal reference and supplies visual and variable-wise deviation evidence to a frozen vision-language model~\cite{bai2025qwen25vl} that ranks the likely responsible variables, grounding both stages in the same relational evidence.

On TSB-AD-M~\cite{liu2024tsbad}, TRACE achieves 0.436 VUS-PR, the highest reported performance among multimodal methods, and on SWaT and MSDS it provides root-cause localization competitive with methods trained on the target systems~\cite{goh2016swat,nedelkoski2020msds}. Our contribution is not a new visual primitive but the demonstration, with supporting analysis, that dependency-ordered joint-state geometry makes multivariate anomalies detectable and explainable by frozen models without any training.

Our contributions are:
\begin{itemize}
    \item \textbf{Dependency-aware trajectory rendering}, a training-free visual representation that encodes the joint state distribution and cross-variable dependencies of a multivariate window as the geometry of a single image.
    \item \textbf{Training-free anomaly detection:} with a frozen vision encoder and a normal-reference memory, TRACE attains 0.436 VUS-PR on TSB-AD-M, the highest reported performance among multimodal methods.
    \item \textbf{VLM-guided root-cause explanation:} a decoupled second stage that converts detection evidence into structured visual and variable-wise deviation packets for a frozen VLM, yielding competitive training-free root-cause localization on SWaT and MSDS.
    \item \textbf{An empirical analysis of the detection-attribution trade-off:} joint trajectory renderings improve relational anomaly detection but limit direct spatial variable attribution, motivating decoupled detection and explanation.
\end{itemize}

\section{Related Work}

\paragraph{Multivariate Time-Series Anomaly Detection.}
Deep detectors based on reconstruction, forecasting, or association modeling~\cite{su2019omnianomaly,xu2022anomalytransformer,tuli2022tranad} dominate multivariate TSAD, but they are trained per dataset, and large-scale evaluations report unstable rankings across domains and metrics~\cite{schmidl2022anomaly,liu2024tsbad}. This has motivated foundation-model approaches that transfer pretrained sequence models to time-series tasks~\cite{jin2024timellm}, including anomaly detection with adapted language backbones~\cite{zhou2023ofa}. These methods pursue generality, yet they operate on numeric or tokenized inputs and typically still require task-specific fine-tuning or per-dataset adaptation. TRACE follows the generality goal but changes the modality: it requires no task-specific training and no encoder adaptation, and uses no anomaly labels at inference.

\paragraph{Visual Foundation Models for Time Series.}
Imaging functions such as Gramian angular fields and recurrence plots~\cite{wang2015imaging} established that temporal structure can be encoded visually. Recent work applies pretrained vision and vision-language models to line charts: VLM4TS uses a frozen visual screening stage and VLM refinement for univariate detection~\cite{vlm4ts2026}, while MLLM4TS extends to multivariate series through horizontally stacked channel plots and task-specific fine-tuning~\cite{mllm4ts2025}. However, these keep variables as separate traces in a composite image, leaving cross-variable relations to be inferred from spatial arrangement rather than represented explicitly as joint trajectories. TRACE instead adapts parallel coordinates~\cite{inselberg1985parallel}, a classical visualization of multivariate relationships, into a window-level trajectory rendering with dependency-based axis ordering, and remains training-free.

\paragraph{Root-Cause Analysis for Multivariate Anomalies.}
RCA is traditionally decoupled from detection: given an alarm, attribution methods rank responsible variables via per-dimension reconstruction error~\cite{su2019omnianomaly}, causal-mechanism violations~\cite{yang2022causal}, or spatiotemporal graphical models~\cite{liu2018rootcause}. Perturbation-based explanation can produce out-of-distribution artifacts; conditional attribution contrasts an anomaly with contextually similar normal states in learned latent spaces~\cite{mishra2026conditional}, though it relies on trained encoders. Recent multimodal systems use language or vision-language models for anomaly interpretation and fault diagnosis, through few-shot prompting or task-specific instruction tuning~\cite{tama2024,gfia2025,faultgpt2025}. TRACE instead uses a frozen VLM to rank variables from multivariate anomaly-to-normal evidence without training a detector, attribution model, or VLM.
\begin{figure*}[!th]
    \centering
    \includegraphics[width=0.98\textwidth]{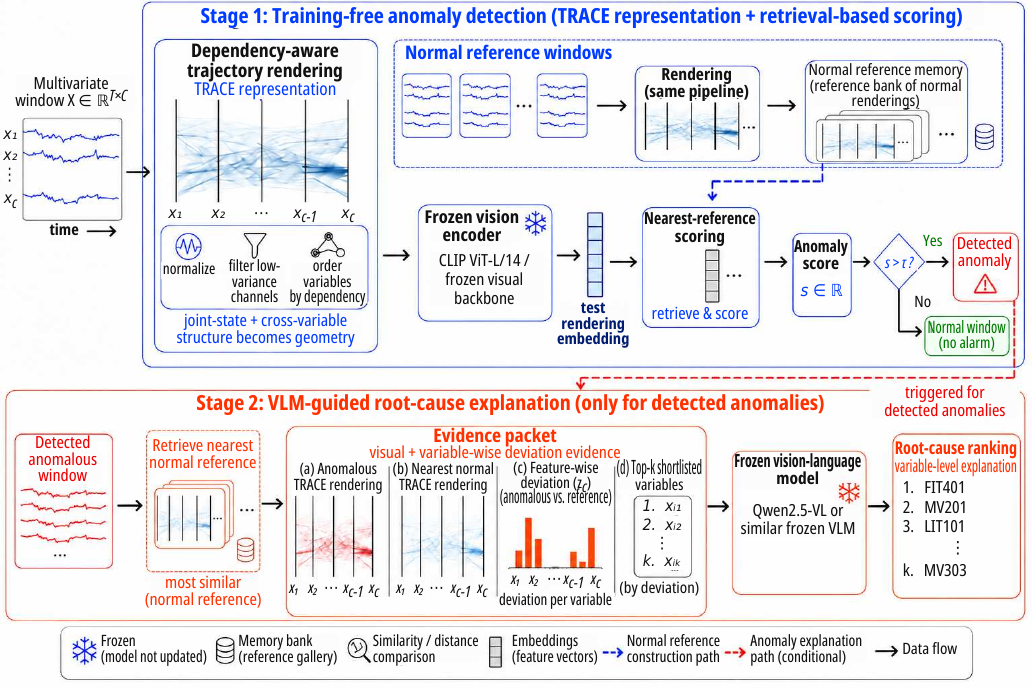}
    \caption{Overview of TRACE. Stage 1: anomaly detection. Each multivariate window is normalized, ordered by dependency-based variable ordering, and rendered as a trajectory image. A frozen CLIP encoder embeds the rendering and scores it against a reference memory constructed from normal windows; thresholding applies only in
    deployment, while benchmark evaluation uses the raw scores. Stage 2: root-cause explanation. For each detected anomaly, TRACE retrieves its nearest normal reference and constructs an evidence packet containing anomalous and normal renderings, per-variable deviations, and top-$k$ candidate variables. A frozen vision-language model produces a ranked variable-level explanation. Both stages operate without training or encoder adaptation, using only normal reference data at inference.}
    \label{fig:architecture}
\end{figure*}

\section{TRACE}
Figure~\ref{fig:architecture} gives an overview of the architecture. TRACE consists of a rendering step shared by both stages, a training-free visual detection stage (Stage~1), and a VLM-guided explanation stage (Stage~2) that is invoked only for detected anomalies.

\subsection{Problem Formulation}
We consider a multivariate time series with $C$ variables, from which sliding windows of length $T$ and stride $\delta$ are extracted as $X_i \in \mathbb{R}^{T \times C}$. We are given a reference set $\mathcal{D} = \{X_1, \ldots, X_{n_{\mathrm{ref}}}\}$ of windows from normal operation only, and no anomaly labels are used to build the
memory, adapt the encoder, or score windows. TRACE addresses two tasks. \emph{Detection:} assign an anomaly score $\bar{s}_t \in \mathbb{R}$ to every timestep $t$, where higher scores indicate more anomalous behavior. \emph{Explanation:} for a window flagged as anomalous, rank the $C$ variables by their likely responsibility; we treat explanation as responsibility ranking, not causal discovery. TRACE is training-free but not hyperparameter-free: no encoder, renderer, or detector parameters are learned, while configuration is selected on the labeled tuning split and detection relies on normal-reference data.

\subsection{Dependency-Aware Trajectory Rendering}
The rendering operator $\mathcal{R}$ maps a window $X \in \mathbb{R}^{T \times C}$ to an RGB image $I = \mathcal{R}(X)$. It has three components.

\paragraph{Normalization.}
Each variable is min-max normalized with statistics computed on the normal reference data only. Let $m_c$ and $M_c$ denote the minimum and maximum of variable $c$ over $\mathcal{D}$. Then
\begin{equation}
    \tilde{x}_{t,c} = \operatorname{clip}\!\left(
    \frac{x_{t,c} - m_c}{M_c - m_c + \varepsilon},\; 0,\; 1 \right),
    \label{eq:norm}
\end{equation}
with a small constant $\varepsilon > 0$ for numerical stability. Test values outside the normal range saturate at the top or bottom of the rendering; such saturation is itself a visible deviation from normal geometry.

\paragraph{Dependency-aware variable ordering.}
Adjacent placement determines which cross-variable relations render as local geometry, so order matters. On the normal reference data we compute pairwise Pearson correlations $\rho_{c,c'}$, form the dissimilarity $d(c,c') = 1 - |\rho_{c,c'}|$, and take the average-linkage clustering leaf order as the variable permutation $\pi$, tending to place strongly correlated variables at neighboring positions. The ordering is correlational, not causal. When $C > C_{\max}$, the lowest-variance variables are dropped until $C \le C_{\max}$.

\paragraph{Trajectory rendering.}
The $C$ ordered variables are assigned equally spaced horizontal positions $u_1 < \cdots < u_C$. Each timestep $t$ is drawn as one polyline through the points $\left(u_j,\, \tilde{x}_{t,\pi(j)}\right)_{j=1}^{C}$, and all $T$
polylines are overlaid in a single uniform color with partial transparency, without tick labels or extraneous plot decorations (renderings across datasets: App.~\ref{sec:supp_gallery}, Fig.~\ref{fig:supp_gallery}). The vertical position at $u_j$ encodes one variable's state, and the segment geometry between adjacent positions encodes the joint state of correlated variable pairs. Stable cross-variable relations produce a coherent bundle; a relational anomaly, where each variable stays within its normal range but the joint configuration deviates, distorts the bundle through crossings (Figure~\ref{fig:teaser}). By construction, the rendering is invariant to permutations of timesteps within a window: it encodes which joint states occur, not their order, reflecting our assumption that normal operation occupies a stable joint state region. Temporal events remain visible when they change which states are visited, and time localization comes from the overlapping windows of Eq.~\eqref{eq:timestep}.

\subsection{Stage 1: Visual Anomaly Detection}

\paragraph{Patch memory bank.}
A frozen CLIP image encoder maps a rendering $I$ to $N$ patch-token embeddings $\{\mathbf{p}_1, \ldots, \mathbf{p}_N\}$, $\mathbf{p}_i \in \mathbb{R}^{D}$, arranged on a regular spatial grid. All embeddings are $\ell_2$-normalized, denoted $\hat{\mathbf{p}} = \mathbf{p} / \lVert \mathbf{p} \rVert_2$. The memory bank collects the normalized patch embeddings of all normal reference renderings:
\begin{equation}
    \mathcal{M} = \bigl\{ \hat{\mathbf{p}}_i(X) \;\big|\;
    X \in \mathcal{D},\; i = 1, \ldots, N \bigr\}
    \label{eq:memory}
\end{equation}
No coreset subsampling is applied, and nearest-neighbor search is exact.

\paragraph{Anomaly scoring.}
For a test rendering with patch embeddings $\{\hat{\mathbf{p}}_1, \ldots, \hat{\mathbf{p}}_N\}$, each patch is scored by its cosine dissimilarity to the nearest normal patch:
\begin{equation}
    a_i = \tfrac{1}{2}\Bigl( 1 - \max_{\hat{\mathbf{q}} \in \mathcal{M}}
    \hat{\mathbf{p}}_i^{\top} \hat{\mathbf{q}} \Bigr)
    \;\in\; [0, 1]
    \label{eq:patchscore}
\end{equation}
The patch scores $\{a_i\}$ form a spatial anomaly map over the rendering. The window score is the mean over the map,
\begin{equation}
    s(X) = \frac{1}{N} \sum_{i=1}^{N} a_i ,
    \label{eq:windowscore}
\end{equation}
and the per-timestep score averages all windows that contain the timestep:
\begin{equation}
    \bar{s}_t = \frac{1}{|\mathcal{W}(t)|}
    \sum_{X_i \in \mathcal{W}(t)} s(X_i),
    \qquad
    \mathcal{W}(t) = \{ X_i \mid t \in X_i \}
    \label{eq:timestep}
\end{equation}
Mean pooling in Eq.~\eqref{eq:windowscore} and all scoring hyperparameters were selected on the benchmark tuning split only (Section~\ref{sec:ablations}). This stage matches the nearest-neighbor patch-memory paradigm of industrial visual anomaly detection~\cite{roth2022patchcore}, transferred to time series through the rendering $\mathcal{R}$: the entire detector is the frozen encoder, the memory $\mathcal{M}$, and Eqs.~\eqref{eq:patchscore}-\eqref{eq:timestep}.

\subsection{Stage 2: VLM-Guided Root-Cause Analysis}

The rendering that enables Stage~1 is deliberately joint: variables share one canvas, and the encoder aggregates them into $N$ spatial patches whose horizontal resolution is far below $C$ for realistic systems. Direct spatial attribution over the anomaly map is therefore structurally under-resolved, which we analyze as a detection-attribution trade-off in Section~\ref{sec:tradeoff}. Stage~2 consequently decouples explanation from the anomaly map and instead reasons over explicit anomaly-to-normal evidence.

\paragraph{Nearest-normal retrieval.}
Let $\mathbf{g}(X) \in \mathbb{R}^{D}$ denote the global (CLS) embedding of the rendering $\mathcal{R}(X)$ under the same frozen encoder. For an anomalous window $X^{a}$, the nearest normal reference is
\begin{equation}
    X^{\star} = \arg\max_{X' \in \mathcal{D}}
    \frac{\mathbf{g}(X^{a})^{\top} \mathbf{g}(X')}
    {\lVert \mathbf{g}(X^{a}) \rVert_2 \, \lVert \mathbf{g}(X') \rVert_2}
    \label{eq:retrieval}
\end{equation}
$X^{\star}$ serves as a contextually similar normal reference: the normal state most compatible with the anomalous observation.

\paragraph{Evidence packet.}
TRACE contrasts $X^{a}$ with $X^{\star}$ and assembles four evidence components: (a) the anomalous rendering $\mathcal{R}(X^{a})$; (b) the nearest-normal rendering $\mathcal{R}(X^{\star})$; and (c) per-variable deviation statistics. Denoting $\mu^{a}_{c}$, $\sigma^{a}_{c}$ and $\mu^{\star}_{c}$, $\sigma^{\star}_{c}$ as the mean and standard deviation of variable $c$ over $X^{a}$ and $X^{\star}$, these comprise the signed mean shift and the dispersion change,
\begin{equation}
    \Delta_c = \mu^{a}_{c} - \mu^{\star}_{c},
    \qquad
    \Delta^{\sigma}_c = \sigma^{a}_{c} - \sigma^{\star}_{c},
    \label{eq:delta}
\end{equation}
together with the underlying means and standard deviations; and (d) a shortlist of the top-$k$ variables ranked by the standardized shift
\begin{equation}
    z_c = \frac{|\Delta_c|}{\max(\sigma^{\star}_{c},\, \epsilon)}
    \label{eq:zscore}
\end{equation}

\paragraph{VLM ranking.}
The evidence packet, together with a task instruction, is passed to a frozen vision-language model, which returns a ranking of the most likely responsible variables in constrained JSON (full prompt and output schema: App.~\ref{sec:supp_prompts}. A parser accepts plain or code-fenced JSON; if parsing fails, it extracts valid variable names from the response text. The VLM combines the visual comparison, which conveys how severe and how diffuse the deviation is relative to the normal reference, with the numerical evidence that
supplies names and magnitudes ($\Delta_c$, $\Delta^\sigma_c$, $z_c$, and the shortlist). No component of Stage~2 is trained: the encoder, the retrieval, and the VLM are all frozen.

\begin{table*}[!ht]
\setlength{\tabcolsep}{3pt}
\renewcommand{\arraystretch}{1}
\centering
\begin{tabular}{l|cc|ccc|cccc|c}
\toprule
 & \multicolumn{2}{c|}{Statistical} & \multicolumn{3}{c|}{NN}
 & \multicolumn{4}{c|}{FM / Multimodal} & \\
Domain & PCA & KMeansAD & CNN & OmniAnom. & LSTMAD
 & OFA & MMPAD & Time\_RCD & MLLM4TS & TRACE\\
\midrule
Environment   & \textbf{1.000} & 0.862 & \underline{0.998} & 0.813 & 0.991 & 0.909 & 0.772 & 0.190 & \textbf{1.000} & 0.704 \\
Facility      & 0.678 & 0.363 & 0.529 & 0.535 & 0.590 & 0.647 & 0.504 & \textbf{0.711} & 0.679 & \underline{0.697} \\
Finance       & 0.103 & 0.020 & 0.022 & 0.021 & 0.022 & \textbf{0.156} & 0.012 & 0.036 & \underline{0.143} & 0.053 \\
HumanActivity & \underline{0.278} & 0.093 & 0.165 & 0.197 & 0.183 & 0.110 & \textbf{0.317} & 0.267 & 0.122 & 0.198 \\
Medical       & 0.113 & 0.187 & 0.188 & 0.300 & 0.153 & 0.083 & \textbf{0.562} & 0.182 & 0.131 & \underline{0.453} \\
Sensor        & 0.090 & \textbf{0.255} & 0.164 & 0.115 & 0.128 & 0.125 & 0.075 & 0.172 & 0.194 & \underline{0.249} \\
\midrule
Overall       & 0.310 & 0.295 & 0.313 & 0.312 & 0.307 & 0.296 & \underline{0.354} & 0.317 & 0.349 & \textbf{0.436} \\
\bottomrule
\end{tabular}
\caption{VUS-PR on TSB-AD-M by domain, official 180-signal evaluation split. Baseline results are taken from the TSB-AD-M benchmark~\cite{liu2024tsbad} and~\cite{mllm4ts2025}; TRACE (ours). Best/second-best values are bold/underlined.}
\label{tab:detection}
\end{table*}

\section{Experiments}
\subsection{Experimental Setup}
\label{sec:setup}

\paragraph{Datasets.}
Anomaly detection is evaluated on TSB-AD-M~\cite{liu2024tsbad}, comprising 180 multivariate evaluation signals across six domains; all hyperparameters are selected on the official tuning split only. Root-cause explanation is evaluated on SWaT~\cite{goh2016swat}, a water-treatment testbed with annotated attacks on identified sensors and actuators, and MSDS~\cite{nedelkoski2020msds}, a distributed-system benchmark with annotated fault sources.

\paragraph{Baselines.}
For detection we use the benchmark's strongest statistical, neural, and foundation-model baselines: PCA \cite{aggarwal2016introduction}, KMeansAD \cite{yairi2001fault}, CNN \cite{munir2018deepant}, OmniAnomaly \cite{su2019omnianomaly}, LSTMAD \cite{malhotra2015lstmad}, OFA \cite{zhou2023ofa}, the fine-tuned multimodal MLLM4TS~\cite{mllm4ts2025}, MMPAD \cite{yeh2026mmpad}, and Time\_RCD \cite{lan2025timercd}. For explanation we compare against AERCA \cite{han2025root}, KernelSHAP \cite{lundberg2017unified}, ShaTS \cite{de2025shats}, and the trained CondAttr-VAE and CondAttr-UMAP models of \citet{mishra2026conditional}. Configuration selection uses only the official TSB-AD-M tuning split, whose labels serve solely to compute VUS-PR; the configuration is applied unchanged to SWaT and MSDS.

\paragraph{Metrics.}
Detection uses VUS-PR. Explanation uses top-K Recall (R@K): per annotated event, the fraction of ground-truth responsible variables in the top K, averaged over events. Within each event the input is its highest Stage-1-scoring window, so R@K measures localization conditional on known events, not end-to-end detection. We additionally report CW-RCS and Temporal-HM~\cite{mishra2026conditional}.

\paragraph{Implementation.}
Windows use $T{=}100$, $\delta{=}50$; renderings are $224\times224$ RGB with $C_{\max}{=}96$ (full configuration: App.~\ref{sec:supp_repro}, Table~\ref{tab:supp_hparams}). Stage~1 uses frozen CLIP ViT-L/14, giving $N{=}256$ patch tokens of dimension $D{=}1024$ per rendering, with exact nearest-neighbor search. Stage~2 uses frozen Qwen2.5-VL-32B~\cite{bai2025qwen25vl} with greedy decoding and a top-$k{=}20$ shortlist (shortlist-size sensitivity: Table~\ref{tab:shortlist}). Stage 1 uses no stochastic sampling, and Stage 2 uses greedy decoding; we therefore report single runs, and bootstrap intervals (Section \ref{sec:detection_results}) quantify sampling variation across signals and events.

\subsection{Multivariate Anomaly Detection Results}
\label{sec:detection_results}
Table~\ref{tab:detection} reports VUS-PR on TSB-AD-M. TRACE achieves $0.436$ overall (95\% CI [0.384, 0.491] over 180 signals), the best result in the comparison ($+0.082$ over MMPAD, $+0.087$ over the fine-tuned MLLM4TS), using a frozen encoder and a normal-reference memory only.

The decisive property is consistency. TRACE wins no single domain but is the only method in the top two of the three largest domains (Sensor, Facility, Medical; 160 of 180 signals), whereas per-domain winners collapse elsewhere (e.g., MMPAD: 0.075 on Sensor; MLLM4TS: 0.131 on Medical), mirroring the ranking instability reported by the benchmark~\cite{liu2024tsbad}. Finance (a single signal) is anecdotal, and Environment is the one sizeable domain where TRACE trails, where saturated statistical baselines indicate strong per-channel structure (Section~\ref{sec:tradeoff}).

The MLLM4TS comparison is the closest system-level contrast: both give a pre-trained backbone a visual view of the same windows, but MLLM4TS fine-tunes on stacked per-channel plots while TRACE freezes everything and changes only the representation. The difference is largest where anomalies are relational ($+0.321$ Medical, $+0.054$ Sensor).

\begin{table*}[!ht]
\centering
\begin{tabular}{@{}l cc cc cc @{\hspace{14pt}} cc cc cc@{}}
\toprule
 & \multicolumn{6}{c}{SWaT} & \multicolumn{6}{c}{MSDS} \\
\cmidrule(lr){2-7} \cmidrule(lr){8-13}
 & \multicolumn{2}{c}{Recall} & \multicolumn{2}{c}{CW-RCS}
 & \multicolumn{2}{c}{Temp-HM}
 & \multicolumn{2}{c}{Recall} & \multicolumn{2}{c}{CW-RCS}
 & \multicolumn{2}{c}{Temp-HM} \\
Method & @3 & @5 & @3 & @5 & @3 & @5 & @3 & @5 & @3 & @5 & @3 & @5 \\
\midrule
AERCA         & 0.290 & 0.330 & 0.081    & 0.092    & 0.121    & 0.235    & 0.908 & 0.974 & 0.256    & 0.261    & 0.658    & 0.669    \\
KernelSHAP    & 0.055 & 0.064 & 0.004    & 0.004    & 0.064    & 0.078    & 0.311 & 0.467 & 0.050    & 0.093    & 0.343    & 0.498    \\
ShaTS         & 0.393 & 0.513 & 0.122    & 0.134    & 0.422    & 0.519    & 0.915 & \underline{0.986} & 0.462    & 0.489    & 0.911    & 0.916    \\
CondAttr-VAE  & \textbf{0.537} & \textbf{0.601} & \underline{0.245} & \underline{0.253} & 0.503 & \underline{0.562} & 0.948 & \textbf{1.000} & 0.551 & 0.607 & 0.887 & 0.904 \\
CondAttr-UMAP & 0.481 & 0.523 & 0.243    & 0.250    & \underline{0.504}    & \textbf{0.568}    & \underline{0.956} & \textbf{1.000} & \textbf{0.569} & \textbf{0.624} & \underline{0.927} & \textbf{0.959} \\
\midrule
TRACE (ours)  & \underline{0.510} & \underline{0.584} & \textbf{0.246} & \textbf{0.261} & \textbf{0.512} & 0.551 & \textbf{0.961} & \textbf{1.000} & \underline{0.561} & \underline{0.611} & \textbf{0.928} & \underline{0.950} \\
\bottomrule
\end{tabular}
\caption{Root-cause identification on SWaT and MSDS: top-$K$ recall, confidence-weighted root cause (CW-RCS), and the harmonic temporal score (Temporal-HM). Baseline values from~\citet{mishra2026conditional}. Best/second-best values are bold/underlined.}
\label{tab:rca}
\end{table*}

\subsection{Root-Cause Explanation Results}
\label{sec:rca_results}
Table~\ref{tab:rca} reports root-cause identification on SWaT (32 attacks) and MSDS (13 events). On SWaT, TRACE reaches R@3 of 0.510; with only 32 attacks the bootstrap interval is wide (95\% CI [0.344, 0.672]) (all intervals: App.~\ref{sec:supp_stats}) and contains the reported CondAttr-VAE point estimate (0.537), so the available sample does not establish a clear difference between them. On MSDS, TRACE achieves the highest R@3 (0.961, 95\% CI [0.885, 1.000]). Matching methods trained on the target systems, with nothing trained, is the central RCA result. The complementary metrics of \citet{mishra2026conditional} agree: TRACE is best or second-best in 11 of the 12 reported columns across Recall, CW-RCS, and Temporal-HM, so recall alone is not carrying the result (full comparison: Table~\ref{tab:supp_rca_full}).


\subsection{Analysis and Ablations}
\label{sec:ablations}

\begin{table}[t]
\centering
\begin{tabular}{llc}
\toprule
Group & Variant & VUS-PR \\
\midrule
\multirow{3}{*}{Representation}
 & trajectory, corr.\ ordering & \textbf{0.436} \\
 & trajectory, original order  & 0.415 \\
 & per-channel line grid       & 0.382 \\
\midrule
\multirow{3}{*}{Encoder}
 & CLIP ViT-L/14               & \textbf{0.436} \\
 & OpenCLIP ViT-B/16           & 0.424 \\
 & DINOv2                      & 0.380 \\
\midrule
\multirow{3}{*}{Window pooling}
 & mean                        & \textbf{0.436} \\
 & p99                         & 0.403 \\
 & max                         & 0.377 \\
\bottomrule
\end{tabular}
\caption{Ablations on TSB-AD-M (overall VUS-PR). Each group varies one component of the final configuration (first row of each group); all other components are held fixed.}
\label{tab:ablations}
\end{table}

\paragraph{The representation carries the gain.}
Holding the encoder, memory, and scoring fixed and changing only the rendering (Table~\ref{tab:ablations}), the trajectory representation outperforms a per-channel line grid by $+0.054$, and dependency-aware ordering adds $+0.021$ over the original order. The gains concentrate where relational structure dominates: on Sensor, the largest domain, TRACE reaches $0.249$ against $0.197$ (original order) and $0.195$ (line grid). This partitions the improvement in Table~\ref{tab:detection}: the same frozen pipeline with a per-channel view retains only $+0.033$ over the fine-tuned MLLM4TS, so most of TRACE's $+0.087$ margin comes from the representation rather than the training-free paradigm.

\paragraph{Robustness to the backbone.}
All three encoders exceed the best baseline score (0.354): the representation is not tied to one backbone, and even vision-only DINOv2 \cite{oquab2024dinov2} suffices (App.~\ref{sec:supp_encoder_ablation}), though language-image pretraining helps.

\paragraph{Scoring and selection.}
Mean pooling over the anomaly map outperforms percentile and max pooling (full pooling sweep: App. Table~\ref{tab:supp_pooling}), consistent with trajectory distortions being spatially diffuse rather than localized. All selections used the official tuning split only: a more adaptive configuration combining several tuning-split refinements scored lower on tuning (0.512 vs.\ 0.537) (App.~\ref{sec:supp_adaptive}; candidate configurations in App.~\ref{sec:supp_selection}, Table~\ref{tab:supp_selection}) than the simpler deployed configuration, and its evaluation score was also lower (0.405 vs.\ 0.436).

\begin{figure*}[!ht]
    \centering
    \includegraphics[width=\textwidth]{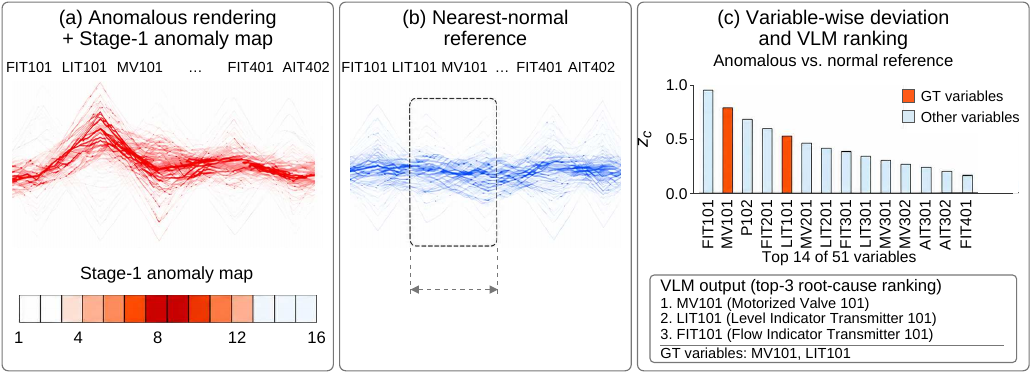}
    \caption{Case study on SWaT attack \#21 (ground truth: MV101, LIT101). (a)~Stage~1 detects the attack, but the 16-column anomaly map spans many of the 51 variable positions: strong detection, coarse localization. (b)~Retrieved nearest-normal reference. (c)~Per-variable standardized deviations $z_c$ (top 14 of 51 shown; ground-truth variables in orange): ranking by deviation alone places LIT101 outside the top~3, while the frozen VLM, integrating visual and numeric evidence, ranks both ground-truth variables in its top~2. Anomalous timesteps are recolored for presentation; the encoder receives uniform renderings.}
    \label{fig:case_study}
\end{figure*}

\paragraph{Is the VLM decorative?}
A natural concern is that the deviation shortlist does the work and the VLM merely re-formats it. Table~\ref{tab:rca_ablation} ablates the evidence packet. Ranking directly by $z_c$ reaches R@3 of 0.281; numeric evidence alone changes little (0.286); the two renderings alone perform poorly (0.094). The full packet reaches 0.510, far ahead of any single source: neither suffices alone, and the VLM combines the global character of the deviation with the per-variable magnitudes. Under a matched candidate space, where numeric-only evidence also ranks over all variables, the gap is $+0.198$ (0.312 vs.\ 0.510; see supplementary \cref{tab:supp_rca_ext}), so the renderings carry substantial signal in combination despite being weak in isolation. Figure~\ref{fig:case_study} illustrates this on SWaT attack \#21: LIT101 falls outside the deviation top-3, yet the VLM ranks both ground-truth variables in its top-2.

\begin{table}[!ht]
\centering
\setlength{\tabcolsep}{4pt}
\begin{tabular}{@{}lcc@{}}
\toprule
Variant & R@3 & R@5 \\
\midrule
Dev.\ ranking (no VLM)   & 0.281 & 0.375 \\
VLM, numeric only        & 0.286 & 0.365 \\
VLM, visual only         & 0.094 & 0.094 \\
VLM, full packet (TRACE) & \textbf{0.510} & \textbf{0.584} \\
\bottomrule
\end{tabular}
\caption{Stage~2 evidence ablation on SWaT (top-$K$ recall over the same 32 attacks and ground truth as Table~\ref{tab:rca}). ``Dev.\ ranking'' orders variables by $z_c$ (Eq.~\ref{eq:zscore}) without a VLM.}
\label{tab:rca_ablation}
\end{table}

\paragraph{Efficiency.}
TRACE requires no training at any stage. Table~\ref{tab:efficiency} summarizes the cost: (derivation: App.~\ref{sec:supp_efficiency}) Stage~1 on an RTX4090, Stage~2 on the H100 serving Qwen2.5-VL-32B. The normal reference for the largest TSB-AD-M signal spans 999 windows, and Stage~2 adds one VLM call per flagged anomaly. For comparison, MLLM4TS requires task-specific fine-tuning of a multimodal model~\cite{mllm4ts2025}.

\begin{table}[!th]
\centering
\small
\setlength{\tabcolsep}{4pt}
\begin{tabular}{@{}lr@{}}
\toprule
Training / fine-tuning              & none \\
Reference build (render + encode)   & $\sim$2-4 min \\
Memory bank size                    & $\le$1.0\,GB \\
Stage~1 inference per window        & $\sim$25-40 ms \\
Stage~2 VLM call per anomaly        & $\sim$4-5 s \\
\bottomrule
\end{tabular}
\caption{Cost of TRACE. Stage~1 on an RTX4090, measured for the largest TSB-AD-M signal; Stage~2 on a H100.}
\label{tab:efficiency}
\end{table}

\subsection{The Detection-Attribution Trade-off}
\label{sec:tradeoff}

\paragraph{Joint rendering wins detection.}
Under the identical frozen pipeline, the trajectory rendering outperforms a per-channel line grid by $+0.054$ VUS-PR (Table~\ref{tab:ablations}). A controlled synthetic diagnostic isolates the mechanism (OpenCLIP; four correlated channels driven by a shared latent): on correlation breaks, where each channel stays locally plausible and only the cross-channel relation deviates, TRACE attains 0.872 AUROC against 0.598 for a per-channel baseline ($+0.274$) (full diagnostic: App.~\ref{sec:supp_synthetic_sec}, Fig.~\ref{fig:supp_synthetic}). Because that baseline renders each channel at full resolution, the gap reflects joint geometry rather than the shared-image resolution of the line grid.

\paragraph{Spatial attribution fails on the anomaly map.}
The same joint encoding, however, does not support direct spatial attribution. On SWaT, patch-column attribution on the anomaly map reaches only R@3 of 0.220, and median-occlusion attribution 0.280; both trail even the simple deviation ranking of Table~\ref{tab:rca_ablation} (0.281). The limitation is structural: SWaT renders 51 variable positions, while CLIP ViT-L/14 at $224\times224$ yields a $16\times16$ patch grid, so multiple variables share each of the 16 patch columns and patch-to-variable attribution is underdetermined before any scoring (Figure~\ref{fig:case_study}a: the map fires broadly while the attack concerns two variables). Nor does per-channel rendering recover attribution: the per-channel line diagnostic reaches only R@3 of 0.032 (full metric rows: App.~\ref{sec:supp_spatial}, Table~\ref{tab:supp_spatial}), so direct spatial attribution fails on every rendering we tested.

\paragraph{Consequence.}
The resolution is not a better anomaly map but a different evidence path: Stage~2 bypasses the map, contrasting the anomalous window with its nearest normal reference and letting a VLM reason over explicit per-variable evidence, raising R@3 from 0.280 (best map-based) to 0.510. The trade-off thus motivates decoupled architectures: one representation optimized for detecting joint deviations, and a separate evidence pathway for explaining them.

\paragraph{Limitations.}
TRACE assumes clean normal reference data: normalization statistics, variable ordering, and the patch memory all derive from it, so a contaminated reference would affect both detection and explanation (App.~\ref{sec:mem_cont_cov}, Tables~\ref{tab:mem-size} and~\ref{tab:mem-contam}). Second, the rendering shares a fixed resolution across variables, so very wide systems lose per-variable separability and are capped at $C_{\max}$ channels, and it is permutation-invariant within a window, so we scope our claims to joint-state and relational anomalies; purely order-defined anomalies such as phase reordering are not directly represented (App.~\ref{sec:supp_synthetic_sec}). Finally, Stage~2 quality is bounded by the frozen VLM (backbone sensitivity and cross-family transfer: Table~\ref{tab:supp_vlm}). Anonymizing variable names and removing plant topology from the prompt costs only 0.038 R@3 (App.~\ref{sec:supp_rca}), indicating the ranking relies on the supplied evidence rather than memorized dataset knowledge.

\section{Conclusion}
We presented TRACE, a training-free framework for multivariate time-series anomaly detection and root-cause explanation. Its core is a dependency-aware trajectory rendering that turns the joint states of a window and the dependencies among its variables into the geometry of a single image, which a frozen vision encoder scores against normal references and a frozen VLM interrogates for explanations. TRACE achieves the best reported VUS-PR among multimodal methods on TSB-AD-M and competitive training-free root-cause identification on SWaT and MSDS, and our analysis identifies a detection-attribution trade-off: renderings that expose joint deviations reduce the per-variable separability that direct attribution needs, motivating decoupled evidence pathways. Beyond the specific system, our results carry a broader implication: a frozen vision encoder, given the right rendering, matches or exceeds the detectors trained for the task, indicating that pretrained visual and vision-language models already contain much of what anomaly detection and explanation require. A natural next step is to couple the two stages more tightly, letting detection evidence such as anomaly maps and patch embeddings serve directly as features for VLM reasoning, toward a single visual pathway that detects and explains.

\section*{Acknowledgments}
This work was partially funded by the German Federal Ministry of Research, Technology and Space (BMFTR) under grant agreements No.~16IW24009 (COPPER) and No.~16KIS2402K (Open6GHub+).


\bibliography{aaai2027}


\clearpage

\setcounter{section}{0}
\setcounter{table}{0}
\setcounter{figure}{0}
\setcounter{equation}{0}
\setcounter{secnumdepth}{2}
\renewcommand{\theHsection}{supp.\arabic{section}}
\renewcommand{\theHtable}{supp.\arabic{table}}
\renewcommand{\theHfigure}{supp.\arabic{figure}}
\renewcommand{\theHequation}{supp.\arabic{equation}}
\renewcommand{\thesection}{S\arabic{section}}
\renewcommand{\thetable}{S\arabic{table}}
\renewcommand{\thefigure}{S\arabic{figure}}
\renewcommand{\theequation}{S\arabic{equation}}
\ifSubfilesClassLoaded{%
  \title{Technical Appendix for\\
  TRACE: Training-Free Visual Anomaly Detection and Root-Cause Explanation for Multivariate Time Series}
  \author{Anonymous submission}
  \affiliations{Anonymous submission}
  \maketitle
}{%
  \twocolumn[\begin{center}
  \Large\bfseries Technical Appendix for\\
  TRACE: Training-Free Visual Anomaly Detection and Root-Cause Explanation for Multivariate Time Series
  \end{center}\bigskip]
}

\section{Detection Ablations}
\label{sec:supp_detection}
All experiments in this section use the final configuration of the main paper unless a single component is stated as varied. Scores are VUS-PR; selection always uses the official tuning split. Sweeps were run in two contexts: the early probes (kNN, window/stride, style, filtering, ordering) used a max-pooling OpenCLIP base configuration whose tuning score was 0.469; the pooling sweep showed that replacing max with mean pooling raises this same base to 0.532. The final configuration replaces the encoder with CLIP ViT-L/14 and scores 0.537 on tuning and 0.436 on the full evaluation.

\subsection{Representation Ablation: Per-Domain Breakdown}
Table~\ref{tab:supp_repr} expands the representation ablation of the main paper by domain. The trajectory rendering with correlation-based ordering is not uniformly best: the line grid is slightly ahead on Environment, and the original order edges ahead on HumanActivity (eight signals). The gains concentrate on Sensor, Medical and Facility, the
three largest domains, which is where relational structure dominates and where the overall improvement comes from.

\begin{table}[!ht]
\centering
\small
\setlength{\tabcolsep}{4pt}
\begin{tabular}{@{}lccc@{}}
\toprule
Domain & corr.\ ordering & original order & line grid \\
\midrule
Environment   & 0.704 & 0.704 & \textbf{0.718} \\
Facility      & \textbf{0.697} & 0.689 & 0.684 \\
Finance       & \textbf{0.053} & 0.046 & 0.026 \\
HumanActivity & 0.198 & \textbf{0.226} & 0.183 \\
Medical       & \textbf{0.453} & \textbf{0.453} & 0.452 \\
Sensor        & \textbf{0.249} & 0.197 & 0.195 \\
\midrule
Overall       & \textbf{0.436} & 0.415 & 0.382 \\
\bottomrule
\end{tabular}
\caption{Per-domain VUS-PR for the representation ablation. Same
frozen pipeline throughout; only the rendering changes.}
\label{tab:supp_repr}
\end{table}

\subsection{Encoder Ablation}
\label{sec:supp_encoder_ablation}
The main paper reports overall scores for CLIP ViT-L/14 (0.436), OpenCLIP ViT-B/16 (0.424), and DINOv2 (0.380). Two observations are worth adding. First, all three exceed the strongest baseline in the main comparison (0.354), so the representation, not a particular backbone, carries the result. Second, the gap between the two language-image encoders is small despite the difference in model size, whereas the vision-only DINOv2 loses more, suggesting that language-image pretraining contributes beyond raw capacity.

\subsection{Window Pooling Sweep}
Table~\ref{tab:supp_pooling} reports the full pooling sweep. Mean pooling wins on the tuning split, which is the basis on which it was selected. The evaluation columns are reported after the fact and show the same ordering; they played no role in the choice. Max pooling is the clear outlier: trajectory distortions spread across many patches, so a single-patch maximum is noisy.

\begin{table}[!th]
\centering
\small
\setlength{\tabcolsep}{4pt}
\begin{tabular}{@{}lccc@{}}
\toprule
Pooling & Tuning & Eval (CLIP) & Eval (OpenCLIP) \\
\midrule
mean      & \textbf{0.532} & \textbf{0.436} & \textbf{0.424} \\
p99       & 0.526 & 0.403 & 0.397 \\
top-1\%   & 0.525 & 0.401 & 0.389 \\
top-5\%   & 0.523 & 0.404 & 0.401 \\
p95       & 0.523 & 0.408 & 0.409 \\
max       & 0.469 & 0.377 & 0.362 \\
\bottomrule
\end{tabular}
\caption{Window pooling sweep (VUS-PR). Tuning-split values are in the OpenCLIP base configuration; evaluation
values are reported for both encoders where available.}
\label{tab:supp_pooling}
\end{table}

\subsection{kNN Memory Sweep}
Table~\ref{tab:supp_knn} varies the number of neighbors in the patch memory search (tuning split, base configuration). $k{=}1$ is best and the trend is monotone: averaging over more neighbors pulls every patch's distance toward the bank average, diluting exactly the contrast between normal geometry and distorted trajectories that the score relies on.

\begin{table}[!th]\centering\small
\begin{tabular}{@{}lcccc@{}}
\toprule
$k$ & 1 & 2 & 3 & 5 \\
VUS-PR & \textbf{0.469} & 0.460 & 0.454 & 0.451 \\
\bottomrule
\end{tabular}
\caption{kNN neighbors (tuning-split VUS-PR, base configuration).}
\label{tab:supp_knn}
\end{table}

\subsection{Per-Axis Probes: Window, Stride, Style, Filtering, and Ordering}
\label{sec:supp_probes}
Per-axis probes in the base configuration found tuning-split gains for shorter windows with dense stride (T75/S18: 0.492; T100/S25: 0.484; vs.\ T100/S50: 0.469) and for heavier line styles (blue-bold: 0.493; thin: 0.493; vs.\ default: 0.469). Colouring traces by timestep, which encodes temporal order and therefore breaks the permutation invariance discussed in the main paper, reached 0.475, a small +0.006 over the uniform overlay. Similarly, min\_std${=}0.05$ with signed-correlation ordering reached 0.517 on tuning. These per-axis winners fed the adaptive combined configuration of Section~\ref{sec:supp_adaptive}, which underperformed the simple final configuration on both tuning and evaluation; the final configuration therefore retains T100/S50, the default style, min\_std${=}0$, and $|\rho|$-based ordering. We report the probes for completeness: individually promising refinements did not survive combination, a pattern we suspect reflects overfitting of interacting rendering choices to the tuning split.

\subsection{Negative Result: Adaptive Configuration Combination}
\label{sec:supp_adaptive}
During development we assembled a configuration that combined several individually promising tuning-split refinements. It scored 0.512 on the tuning split against 0.537 for the final configuration, so the simpler configuration was selected. Its evaluation score was also higher (0.436 vs.\ 0.405), reported here only as a post-hoc observation. We include this comparison to document that the deployed configuration was not the product of aggressive tuning-split optimization: stacking individually promising refinements transferred badly even within the tuning split.

\subsection{Configuration Selection}
\label{sec:supp_selection}
Selection was performed over whole configurations rather than one axis at a time. Table~\ref{tab:supp_selection} lists the candidate configurations and their tuning-split scores; the highest-scoring candidate is the configuration reported throughout the paper. The per-axis probes of Section~\ref{sec:supp_probes} were exploratory and were not applied individually: several of them improve on the base configuration in isolation, but the configuration assembling them scores below the final one on tuning, so they were not adopted. Evaluation-split scores appear in this supplement only as outcomes reported after selection was fixed.

\begin{table}[!ht]
\centering
\small
\setlength{\tabcolsep}{4pt}
\begin{tabular}{@{}lcc@{}}
\toprule
Candidate configuration & Tuning & Eval \\
\midrule
CLIP ViT-L/14, mean pooling (final) & \textbf{0.537} & 0.436 \\
OpenCLIP ViT-B/16, mean pooling      & 0.532 & 0.424 \\
Adaptive combination of per-axis probes & 0.512 & 0.405 \\
OpenCLIP ViT-B/16, max pooling (base) & 0.469 & 0.362 \\
\bottomrule
\end{tabular}
\caption{Candidate configurations and tuning-split VUS-PR. Selection uses the tuning column only; the evaluation column is shown for completeness and was not used in selection.}
\label{tab:supp_selection}
\end{table}

\subsection{Memory-Bank Size, Contamination, and Coverage}
\label{sec:mem_cont_cov}
\paragraph{How little reference data is enough?}
TRACE derives three quantities from the normal reference: the patch memory, the per-variable normalization statistics, and the correlation-based variable ordering. We stress all three jointly by rebuilding them from only $N$ normal windows (``strict'' reduction) and re-evaluating detection on TSB-AD-M (Table~\ref{tab:mem-size}). Performance degrades gracefully: five windows already suffice to surpass the trained MLLM4TS and MMPAD detectors, and ten windows surpass xLSTMAD; only the single-window case falls below the stronger trained methods. Reducing the memory bank alone, while keeping normalization and ordering from the full normal split, is more forgiving at a single window and converges to the strict curve by about ten windows. TRACE therefore needs only a small, compact reference, not a large normal corpus.

\begin{table}[!ht]
\centering
\setlength{\tabcolsep}{3.5pt}
\begin{tabular}{lccccc}
\toprule
Normal windows $N$ & 1 & 5 & 10 & 25 & full \\
\midrule
VUS-PR (strict) & 0.325 & 0.387 & 0.405 & 0.417 & 0.436 \\
\bottomrule
\end{tabular}
\caption{Detection under strict reduction of the normal reference (memory, normalization, and ordering all from $N$ windows), TSB-AD-M. Trained reference points: MLLM4TS 0.349, MMPAD 0.354, xLSTMAD 0.392.}
\label{tab:mem-size}
\end{table}

\paragraph{Robustness to contaminated memory.}
We inject synthetic anomalies (spike, level shift, or flat line) into $\rho\%$ of the memory windows, rendered with clean statistics so out-of-range values clip to the axis edge as test anomalies do (Table~\ref{tab:mem-contam}). Detection is essentially unchanged up to 10\% contamination: scores stay within 0.002 VUS-PR of the clean memory under either protocol, with no degradation (the slight rise when contamination also perturbs the normalization statistics is a clipping side-effect, not a real gain). Nearest-neighbor scoring is dominated by the many clean references, so a minority of contaminated entries does not shift the anomaly scores. Enlarging the neighborhood does not help: at 10\% contamination $k=3$ and $k=5$ score 0.4314 and 0.4298, no more robust than $k=1$.

\begin{table}[!ht]
\centering
\setlength{\tabcolsep}{4pt}
\begin{tabular}{lcc}
\toprule
Contamination $\rho$ & Memory only & Memory + norm.\ stats \\
\midrule
0\%  & 0.4355 & 0.4355 \\
1\%  & 0.4354 & 0.4347 \\
5\%  & 0.4349 & 0.4357 \\
10\% & 0.4343 & 0.4371 \\
\bottomrule
\end{tabular}
\caption{Robustness to memory contamination (VUS-PR, TSB-AD-M). ``Memory only'' averages three seeds; ``memory + normalization stats'' is a single seed (seed~0). The $\rho=0$ row is the full clean memory (0.4355, the main result 0.436).}
\label{tab:mem-contam}
\end{table}

\paragraph{Coverage versus quantity.}
How the memory is chosen matters as much as how large it is. We compare four constructions at matched budgets (Table~\ref{tab:mem-coverage}): random sampling (mean over three seeds), first-$N$ windows, uniform striding, and $k$-center coverage selection. At every budget $k$-center is best and significantly beats random under a paired Wilcoxon test (10 windows $p=10^{-5}$, 101/180 files improve; 25 windows $p=0.002$; 10\% of train $p=6\times10^{-4}$), while first-$N$ is consistently worst. The coverage advantage is large enough to trade for raw size: $k$-center at 25 windows matches random at 100, a $4\times$ memory saving, and $k$-center at 10 windows already exceeds random at 25. The gaps are, if anything, understated: at the 25-window budget, 50 of the 180 files have at most 25 normal windows and count as ties under every method.

\begin{table}[!ht]
\centering
\setlength{\tabcolsep}{4pt}
\begin{tabular}{lcccc}
\toprule
Memory size & Random & First-$N$ & Uniform & $k$-center \\
\midrule
10 windows    & 0.4114 & 0.3989 & 0.4201 & \textbf{0.4265} \\
25 windows    & 0.4224 & 0.4161 & 0.4278 & \textbf{0.4313} \\
10\% of train & 0.4136 & 0.4067 & 0.4184 & \textbf{0.4233} \\
\bottomrule
\end{tabular}
\caption{Matched-size memory construction (VUS-PR, TSB-AD-M). Random is the mean over three seeds; $k$-center beats random at every size under a paired Wilcoxon test.}
\label{tab:mem-coverage}
\end{table}

\subsection{Rendered Pipeline vs.\ Numerical Memory}
To confirm that the rendering and vision encoder, not the memory mechanism alone, drive detection, we keep TRACE's memory, nearest-neighbor scoring, and window aggregation but replace the rendered input with the raw flattened window (no rendering, no vision encoder). On TSB-AD-M this numerical control scores markedly lower than the full rendered pipeline (Table~\ref{tab:numctrl}), so the rendered, vision-encoded representation is what carries the gain, not the retrieval scheme. Swapping CLIP for DINOv2 (main paper, Table~3) likewise stays above the strongest trained baseline, so the effect is not tied to a particular encoder either.
\begin{table}[!ht]
\centering
\setlength{\tabcolsep}{3pt}
\begin{tabular}{lc}
\toprule
Pipeline & VUS-PR \\
\midrule
Numerical memory (no rendering, no encoder) & 0.366 \\
TRACE (rendered + CLIP) & \textbf{0.436} \\
\bottomrule
\end{tabular}
\caption{Rendered pipeline vs.\ a numerical-memory control, TSB-AD-M. Both use the same memory, nearest-neighbor scoring, and aggregation.}
\label{tab:numctrl}
\end{table}

\section{Synthetic Relational-Anomaly Diagnostic}
\label{sec:supp_synthetic_sec}

\begin{figure}[!ht]
\centering
\includegraphics[width=\columnwidth]{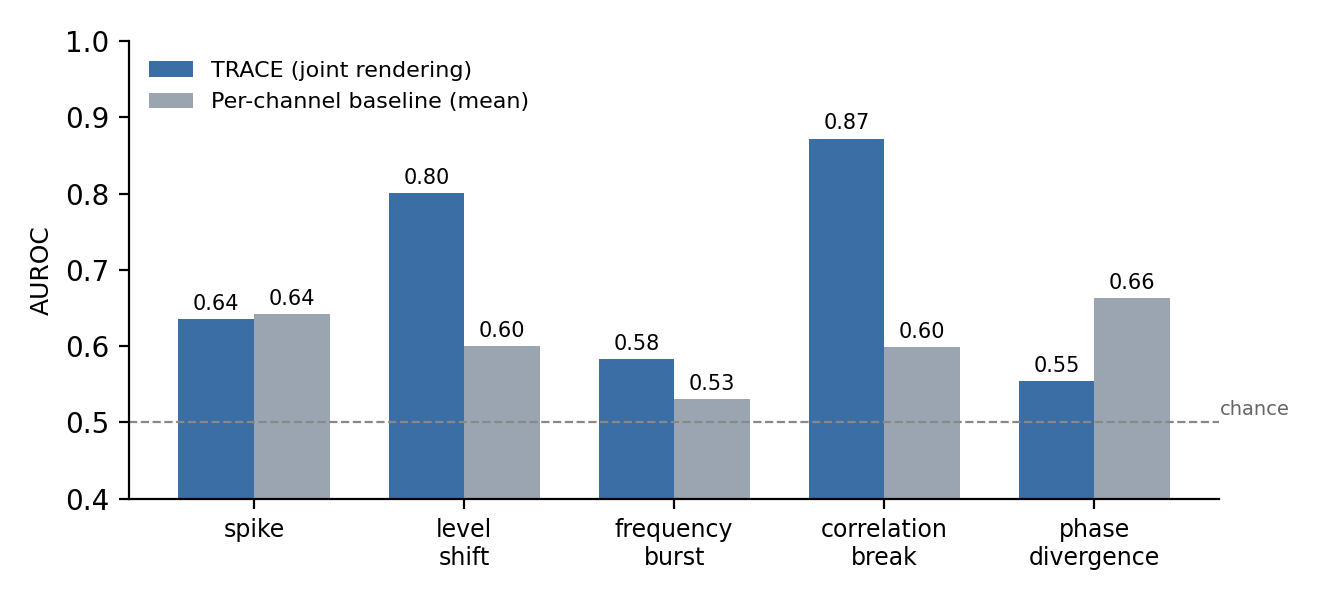}
\caption{Synthetic diagnostic: AUROC by anomaly type for TRACE (joint rendering) versus a per-channel baseline with mean aggregation (100 signals; spike 16, shift 18, frequency burst 16, correlation break 19, phase divergence 31). The joint rendering wins on the relational types and concedes phase divergence, where per-channel temporal shape is the direct signal.}
\label{fig:supp_synthetic}
\end{figure}

\subsection{Data Generation}
The diagnostic uses $C{=}4$ channels of length $T_{\text{long}}{=}5000$ across 100 signals, each generated from a
shared smooth latent driver with per-channel weights and additive noise, so the channels are strongly correlated under normal operation. Five anomaly types are injected: spikes, level shifts, frequency bursts, correlation breaks (one channel switches to an independent driver of matched amplitude), and phase divergence. Correlation breaks and phase divergence are the relational cases: each channel remains locally plausible and only the joint behavior deviates. The diagnostic uses the OpenCLIP configuration with windows of $T{=}100$; it is a controlled probe of the representation, not the flagship pipeline.

\subsection{Results by Anomaly Type}
Figure~\ref{fig:supp_synthetic} compares TRACE against a per-channel baseline that renders and scores each channel independently. Both use the same encoder and scoring; only the rendering differs. Because each channel is rendered in its own full-resolution image, this baseline is not disadvantaged by the pixel budget of a shared grid; any gap
reflects the loss of cross-variable structure, not resolution. Overall, TRACE reaches 0.677 AUROC against 0.615 for the stronger per-channel variant (mean aggregation over channels; max aggregation is weaker at 0.606). The decomposition by type is the informative part, and it matches the design of the representation. The advantage is largest on correlation breaks, where each channel stays locally plausible and only the joint relation deviates: TRACE reaches 0.872 against 0.598 ($+0.274$). Level shifts also favor the joint rendering strongly (0.801 vs.\ 0.600, $+0.201$), and frequency bursts modestly ($+0.053$), plausibly because a shift or burst in one channel also perturbs its rendered relation to the others. On spikes the two are effectively tied ($-$0.006). On phase divergence the per-channel baseline is ahead (0.663 vs.\ 0.554, $-$0.109). This last case follows directly from the permutation invariance of the rendering discussed in the main paper: a phase offset reorders the states a window visits without greatly changing which states occur, so the trajectory bundle is largely unchanged, whereas per-channel renderings capture each channel's own temporal shape directly. The diagnostic therefore delimits the claim: joint geometry pays off when the anomaly lives in the cross-variable relation, and concedes the one type defined purely by temporal reordering.

\section{Spatial Attribution Diagnostics}
\label{sec:supp_spatial}
Table~\ref{tab:supp_spatial} reports the full metric rows behind the trade-off analysis in the main paper, computed over the same 32 SWaT attacks; Figure~\ref{fig:supp_attr} places them on one axis. Patch-column attribution reads the Stage-1 anomaly map directly: each variable is assigned the mean anomaly-map score over the horizontal band covering its rendered position, so variables sharing a patch column receive identical scores; exact ties are broken by original feature-index order, with no deviation-based tie-break. Median occlusion replaces one variable's trajectory with its median and measures the change in window score. The per-channel line diagnostic applies the same memory-bank scoring to per-channel renderings and ranks channels by their individual scores.
\begin{table}[!th]
\centering
\small
\setlength{\tabcolsep}{3.5pt}
\begin{tabular}{@{}lcccccc@{}}
\toprule
Method & R@3 & R@5 & R@10 & P@3 & Hit@3 & MRR \\
\midrule
Patch-column        & 0.220 & 0.280 & 0.548 & 0.086 & 0.258 & 0.264 \\
Median occlusion    & 0.280 & 0.312 & 0.387 & 0.140 & 0.419 & 0.322 \\
Per-channel line    & 0.032 & 0.065 & 0.237 & 0.011 & 0.032 & 0.091 \\
\bottomrule
\end{tabular}
\caption{Spatial attribution diagnostics on SWaT (32 attacks).}
\label{tab:supp_spatial}
\end{table}

None of the three approaches the evidence-based Stage~2 (R@3 of 0.510 in the main paper), and all three trail even the raw deviation ranking (0.281). The structural reason is discussed in the main paper: with 51 rendered variables and 16 patch columns, map-based attribution is underdetermined before any scoring occurs. Patch-column attribution recovers at R@10 (0.548) because ten variables span most of the 16 columns; the resolution limit binds precisely at the small $K$ that matters for actionable explanation.

\begin{figure}[t]
\centering
\includegraphics[width=\columnwidth]{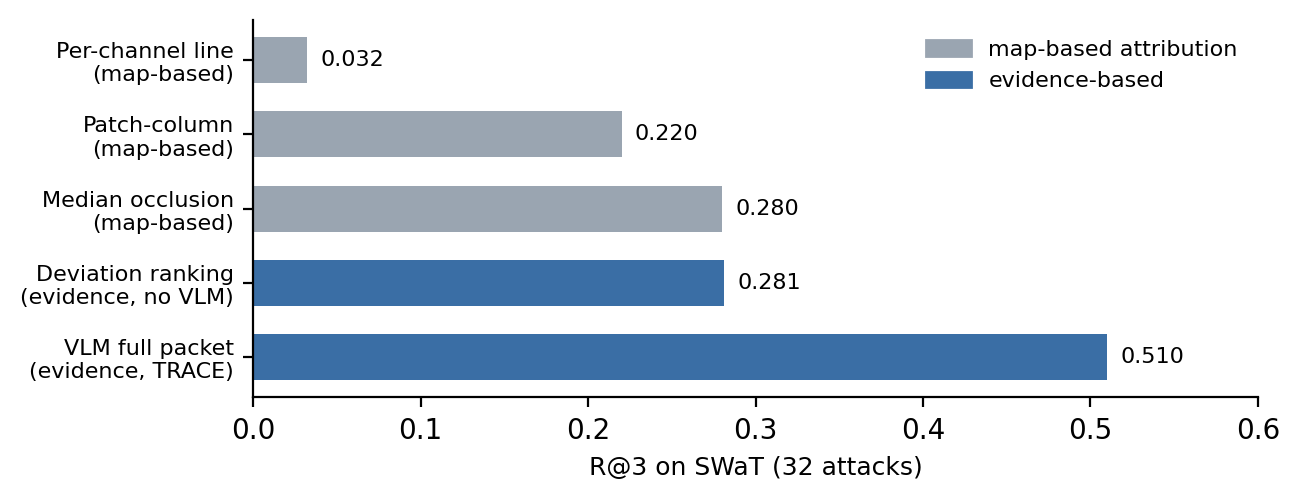}
\caption{R@3 across the attribution spectrum on SWaT. Every
map-based method falls at or below the trivial deviation ranking;
the evidence path of Stage~2 nearly doubles it.}
\label{fig:supp_attr}
\end{figure}

\section{Root-Cause Explanation: Extended Results}
\label{sec:supp_rca}

\subsection{Full Baseline Comparison}
Table~\ref{tab:supp_rca_full} additionally reports three causal-graph baselines ($\epsilon$-Diagnosis, RCD, CIRCA) not included in the main paper, with all baseline values from~\citet{mishra2026conditional}. Their inclusion changes no conclusion: TRACE remains second on SWaT and best at R@3 on MSDS. All methods are scored on the same annotated events; for TRACE the input is the highest Stage-1-scoring window (each baseline uses its own). This conditional protocol measures localization given correct events and does not assess end-to-end effects such as false alarms, missed detections, or operational window selection.

\begin{table}[!ht]
\centering
\small
\setlength{\tabcolsep}{4pt}
\begin{tabular}{@{}l ccc ccc@{}}
\toprule
 & \multicolumn{3}{c}{SWaT} & \multicolumn{3}{c}{MSDS} \\
Method & R@3 & R@5 & R@10 & R@3 & R@5 & R@10 \\
\midrule
$\epsilon$-Diagnosis & 0.125 & 0.125 & 0.375 & 0.266 & 0.452 & 1.000 \\
RCD                  & 0.000 & 0.000 & 0.300 & 0.573 & 0.984 & 1.000 \\
CIRCA                & 0.000 & 0.000 & 0.300 & 0.860 & 0.917 & 1.000 \\
AERCA                & 0.290 & 0.330 & 0.455 & 0.908 & 0.974 & 1.000 \\
KernelSHAP           & 0.055 & 0.064 & 0.138 & 0.311 & 0.467 & 1.000 \\
ShaTS                & 0.393 & 0.513 & 0.601 & 0.915 & 0.986 & 1.000 \\
CondAttr-VAE         & \textbf{0.537} & \textbf{0.601} & \textbf{0.694} & 0.948 & \textbf{1.000} & 1.000 \\
CondAttr-UMAP        & 0.481 & 0.523 & 0.638 & \underline{0.956} & \textbf{1.000} & 1.000 \\
\midrule
TRACE (ours)         & \underline{0.510} & \underline{0.584} & \underline{0.662} & \textbf{0.961} & \textbf{1.000} & 1.000 \\
\bottomrule
\end{tabular}
\caption{Full root-cause comparison, top-$K$ recall. Baseline values
from~\citet{mishra2026conditional}. Best/second-best values are bold/underlined.}
\label{tab:supp_rca_full}
\end{table}

\subsection{Additional System: SMD}
To test generalization beyond the two systems in the main paper, we add a third, the Server Machine Dataset (SMD), which provides many more annotated events than SWaT or MSDS. We evaluate root-cause identification under the identical protocol (annotated events, the highest Stage-1-scoring window per event as input, responsible-variable labels for scoring only) and compare against the trained attribution baselines (Table~\ref{tab:smd}). With no training, TRACE is competitive with the trained CondAttr and ShaTS methods, confirming the result is not specific to SWaT or MSDS.

\begin{table}[!ht]
\centering
\begin{tabular}{lcc}
\toprule
Method & R@3 & R@5 \\
\midrule
ShaTS (trained)    & 0.509 & 0.528 \\
CondAttr (trained) & 0.505 & 0.535 \\
TRACE (ours)       & \textbf{0.512} & \textbf{0.539} \\
\bottomrule
\end{tabular}
\caption{Root-cause identification on SMD (326 annotated events). TRACE uses no training.}
\label{tab:smd}
\end{table}

\subsection{Extended Metrics for the Evidence Ablation}
Table~\ref{tab:supp_rca_ext} expands the evidence ablation of the main paper with precision, hit rate, and mean reciprocal rank. All VLM variants use identical prompts, parser, ground truth. The pattern of the main paper holds on every metric: numeric evidence alone roughly matches the raw deviation ranking, visual evidence alone is weak, and the full packet is ahead on all columns, with the largest relative gain in MRR, i.e., the VLM does not merely recover the right variables but places them higher.

\begin{table}[!ht]
\centering
\small
\setlength{\tabcolsep}{1pt}
\begin{tabular}{@{}lcccccccc@{}}
\toprule
Variant & P@1 & P@3 & P@5 & R@3 & R@5 & Hit@3 & Hit@5 & MRR \\
\midrule
Dev.\ rank        & --    & --    & --    & 0.281 & 0.375 & --    & --    & --    \\
Num.\ (short)     & 0.250 & 0.125 & 0.094 & 0.286 & 0.365 & 0.375 & 0.469 & 0.322 \\
Num.\ (all)       & 0.156 & 0.135 & 0.094 & 0.312 & 0.375 & 0.375 & 0.438 & 0.274 \\
Visual only       & 0.062 & 0.042 & 0.025 & 0.094 & 0.094 & 0.125 & 0.125 & 0.094 \\
Full packet       & \textbf{0.312} & \textbf{0.198} & \textbf{0.144} & \textbf{0.510} & \textbf{0.584} & \textbf{0.562} & \textbf{0.688} & \textbf{0.450} \\
\bottomrule
\end{tabular}
\caption{Extended metrics for the Stage-2 evidence ablation on SWaT. Numeric-only variants rank within the shortlist (short) or over all variables (all). P/Hit/MRR were not logged for the deviation-only ranking.}
\label{tab:supp_rca_ext}
\end{table}

\paragraph{Matched candidate space.}
The shortlist-constrained numeric variant and the full packet differ in both evidence and candidate space, since the latter ranks over all valid variables. We therefore repeat numeric-only ranking over the full list. It reaches R@3 of 0.312, slightly above the shortlist-constrained variant (0.286), so the wider candidate space does not disadvantage numeric evidence; the isolated contribution of the trajectory renderings is +0.198 R@3. The shortlist does sharpen
the top of the ranking, raising P@1 from 0.156 to 0.250 and MRR from 0.274 to 0.322 while capping recall, which is why the full packet supplies both.

\subsection{VLM Backbone Sensitivity}
The main paper notes that Stage-2 explanation quality is bounded by the reasoning ability of the frozen VLM. Table~\ref{tab:supp_vlm} quantifies this by replacing Qwen2.5-VL-32B with the 7B model of the same family, holding the prompt, parser, evidence packet, and the 32 SWaT attacks fixed. Performance degrades but does not collapse: R@3 falls from 0.510 to 0.448 and MRR from 0.450 to 0.410, while precision at rank 1 drops only marginally. The 7B configuration still outperforms every baseline in the main comparison except the trained conditional-attribution methods, and it runs on a single 24\,GB consumer GPU. Two properties of TRACE explain the graceful degradation: the evidence packet supplies explicit, already-ranked deviation evidence, so the VLM performs bounded selection rather than open-ended reasoning, and the output is constrained to a closed list of valid names.

\paragraph{Cross-family transfer.}
To test whether the behavior extends beyond the Qwen family, we re-ran Stage~2 with two other open VLM families, InternVL3 (8B and 38B) and Pixtral-12B, under the identical protocol (prompt, parser, evidence packet, and the 32 SWaT attacks). Explanation quality is comparable across backbones (Table~\ref{tab:supp_vlm}): the larger InternVL3-38B and Pixtral-12B match the deployed Qwen2.5-VL-32B closely, and even the smaller InternVL3-8B stays above the untrained baselines. This indicates that the bounded-selection design, not a particular backbone, carries the result. We use open models for reproducibility and did not evaluate closed models (GPT, Claude).


\begin{table}[!ht]
\centering
\small
\setlength{\tabcolsep}{3pt}
\begin{tabular}{@{}lcccccc@{}}
\toprule
VLM & P@1 & P@3 & R@3 & R@5 & Hit@3 & MRR \\
\midrule
Qwen2.5-VL-32B & \textbf{0.312} & \textbf{0.198} & \textbf{0.510} & \textbf{0.584} & \textbf{0.562} & \textbf{0.450} \\
Qwen2.5-VL-7B  & 0.281 & 0.177 & 0.448 & 0.548 & 0.500 & 0.410 \\
InternVL3-8B           & 0.250 & 0.167 & 0.452 & 0.512 & 0.500 & 0.367 \\
Pixtral-12B            & 0.281 & 0.198 & 0.526 & 0.578 & 0.562 & 0.440 \\
InternVL3-38B          & 0.250 & 0.187 & 0.495 & 0.542 & 0.551 & 0.420 \\
\bottomrule
\end{tabular}
\caption{Stage-2 VLM backbone sensitivity on SWaT (32 attacks,
identical evidence packet and prompt).}
\label{tab:supp_vlm}
\end{table}

\subsection{R@K versus Hit@K}
The two metrics differ when an attack has multiple ground-truth variables. Hit@$K$ scores 1 if \emph{any} ground-truth variable appears in the top $K$; R@$K$ is the \emph{fraction} of ground-truth variables recovered, averaged over events. For a two-variable attack where the ranking recovers one of them, Hit@3 is 1 but R@3 is 0.5. All recall values in the main paper and this supplement are R@$K$; Hit@$K$ appears only in Table~\ref{tab:supp_rca_ext}.

\subsection{Shortlist Recall and Recovery}
Stage~1 passes a top-$k$ shortlist of candidate variables (ranked by the standardized deviation $z_c$) to Stage~2; we check whether it bottlenecks explanation on SWaT. Of the 46 ground-truth responsible-variable instances across the 32 attacks, 32 fall inside the top-20 shortlist. The shortlist is not a hard filter: of the 14 that fall outside, the full evidence packet still recovers 8 in the top 3 and 10 in the top 5, because the renderings and deviation statistics carry information beyond the ranked candidate list. The remaining misses are mostly binary or discrete actuators, whose small window-mean shift is a weak signal regardless of shortlist size. Finally, varying the shortlist size changes final R@3 little (Table~\ref{tab:shortlist}); $k=20$ was fixed before this diagnostic sweep.

\begin{table}[!ht]
\centering
\begin{tabular}{lcccc}
\toprule
Shortlist size $k$ & 10 & 20 & 30 & 40 \\
\midrule
R@3 & 0.479 & 0.510 & 0.505 & 0.500 \\
\bottomrule
\end{tabular}
\caption{Final R@3 versus shortlist size on SWaT (Qwen2.5-VL-32B). $k=20$ is the deployed value.}
\label{tab:shortlist}
\end{table}

\subsection{Evidence Composition Sweep}
Table~\ref{tab:supp_evidence_sweep} varies the evidence given to the VLM (Qwen2.5-VL-32B, same 32 attacks). A correlation-deviation image alone carries no usable signal (A), whether framed as a second stage or as a single-stage baseline (F); adding the shortlist helps only marginally (B), and per-variable deviation statistics provide the
decisive jump (C). The full TRACE packet (D) is best on every metric, and the C-to-D comparison isolates the visual evidence: C and D share identical text evidence (the per-variable deviation statistics $\mu$, $\sigma$, $\Delta_c$, $\Delta^\sigma_c$, and $z_c$, plus the top-$k$ shortlist) and differ only in the attached images, a correlation-deviation matrix in C versus the anomalous and nearest-normal trajectory renderings in D. The renderings are worth +0.093 R@3 over the correlation image, so the trajectory representation specifically, not visual input in general, carries Stage-2's visual signal. Removing the shortlist from the full packet (E) costs a consistent margin. The failure of A and F is equally informative: what matters is not staging but whether the VLM receives explicit per-variable, anomaly-to-normal evidence.

\begin{table}[!ht]
\centering
\small
\setlength{\tabcolsep}{3pt}
\begin{tabular}{@{}llcccc@{}}
\toprule
 & Evidence given to the VLM & P@1 & R@3 & R@5 & MRR \\
\midrule
A & corr.-deviation image only        & 0.000 & 0.000 & 0.026 & 0.016 \\
B & corr.\ image + shortlist          & 0.062 & 0.073 & 0.130 & 0.110 \\
C & corr.\ image + shortlist + dev.\ stats & 0.250 & 0.417 & 0.510 & 0.376 \\
D & full packet (TRACE)               & \textbf{0.312} & \textbf{0.510} & \textbf{0.584} & \textbf{0.450} \\
E & full packet $-$ shortlist         & 0.281 & 0.474 & 0.568 & 0.427 \\
F & single-stage, evidence as in A    & 0.000 & 0.000 & 0.026 & 0.016 \\
\bottomrule
\end{tabular}
\caption{Evidence composition sweep on SWaT (32 attacks). Dev.\ stats denotes the per-variable $\{\mu,\sigma,\Delta_c,\Delta^\sigma_c,z_c\}$.}
\label{tab:supp_evidence_sweep}
\end{table}

\paragraph{Axis-order grounding.}
The renderings carry no tick labels, so a natural question is whether the VLM can associate a horizontal position with a variable name at all. We tested this by adding the left-to-right variable order of the renderings to the prompt, leaving everything else unchanged. Performance moves by 0.035 R@3, small relative to the event-level bootstrap uncertainty. We therefore do not include the axis order in the reported configuration, and we interpret the visual contribution as global rather than positional: the rendering pair conveys how severe and how diffuse the deviation is relative to the normal reference, while the deviation statistics supply the variable-level attribution.

\subsection{Semantic priors and memorization.}
SWaT is widely documented, so a frozen VLM may have encountered its topology and reported attacks during pretraining. Two controls bound this effect. First, configurations that supply the dataset name, plant topology, and valid-name list but withhold the deviation evidence (A and F in Table~\ref{tab:supp_evidence_sweep}) score 0.000: prior knowledge alone does not identify the attacked components. Second, we repeat the full-packet configuration with all variables anonymized to $x_1,\ldots,x_C$ and the topology description removed, retaining the same visual and numeric evidence
(Table~\ref{tab:supp_anon}). R@3 falls only from 0.510 to 0.472 and MRR from 0.450 to 0.400, still well above the numeric-only configuration with full semantics (0.286). The ranking is therefore driven by the evidence packet rather than by memorized dataset knowledge; the small residual is consistent with domain semantics being legitimately useful, as they would be to a human operator who knows that MV101 is a valve and LIT101 a level sensor in the same stage. The prompt itself is generic in structure and was reused for MSDS with only dataset-specific substitutions, so its design was not fitted to the SWaT event set.

\begin{table}[!ht]
\centering
\small
\setlength{\tabcolsep}{1.5pt}
\begin{tabular}{@{}lcccccc@{}}
\toprule
Prompt & P@1 & P@3 & R@3 & R@5 & Hit@3 & MRR \\
\midrule
Full (reported)          & \textbf{0.312} & 0.198 & \textbf{0.510} & \textbf{0.584} & \textbf{0.562} & \textbf{0.450} \\
Anonymized, no topology  & 0.250 & 0.198 & 0.472 & 0.524 & \textbf{0.562} & 0.400 \\
\bottomrule
\end{tabular}
\caption{Effect of removing semantic variable names and plant
topology from the Stage-2 prompt (SWaT, 32 attacks, identical
evidence).}
\label{tab:supp_anon}
\end{table}

\subsection{Statistical Uncertainty}
\label{sec:supp_stats}
Stage-1 uses no stochastic sampling, and Stage-2 uses greedy decoding; we therefore report single runs, and the remaining uncertainty is sampling variation across signals and events. We quantify it by bootstrap resampling of the per-unit scores (10,000 resamples, percentile intervals). On TSB-AD-M (180 signals), TRACE's overall VUS-PR is 0.436 with a 95\% CI of [0.384, 0.491]; the lower bound exceeds the reported point estimate of every baseline in Table 1, so TRACE's interval sits entirely above the baseline estimates, although baseline-level uncertainty was unavailable for a paired comparison. On SWaT (32 attacks), the RCA intervals are necessarily wide: R@3 is 0.510 [0.344, 0.672] and R@5 is 0.584 [0.427, 0.734]. Both contain the corresponding CondAttr-VAE point estimates (0.537, 0.601), so at this sample size the available data do not establish a clear difference between the training-free and trained methods. The MSDS RCA set contains only 13 annotated events. TRACE's R@3 is 0.961 with a wide bootstrap CI of [0.885, 1.000] (10,000 resamples, percentile), reflecting the small sample; the upper bound saturates because most events are fully recovered. R@5 saturates at 1.000 for several methods including TRACE, so its interval is degenerate and is not reported.

\section{Reproducibility and Hyperparameters}
\label{sec:supp_repro}

Table~\ref{tab:supp_hparams} lists the final configuration. Stage-1 detection is deterministic end to end: rendering, ordering, encoding, memory construction, and exact kNN involve no randomness. Stage-2 uses greedy decoding. We therefore report single runs without repeated-run standard deviations; bootstrap intervals quantify sampling uncertainty. On TSB-AD-M a separate memory bank is built per signal from its own normal split; no memory is shared across signals. Seven of the 180 TSB-AD-M evaluation signals exceed $C_{\max}=96$ variables, all from the high-dimensional Opportunity (HumanActivity) recordings; for these, the lowest-variance channels are dropped until $C \le 96$. Because the dropped channels are those with least variation, a low-variance anomalous variable could in principle be removed on such very wide signals. The cap does not fire on any other signal or dataset in our experiments. The variable order is the average-linkage dendrogram leaf order used directly, without optimal-leaf-ordering refinement.

\paragraph{Implementation details.}
Patch tokens are the final hidden states of \texttt{openai/clip-vit-large-patch14} (\texttt{last\_hidden\_state[:, 1:]}), after the vision final layernorm and before the visual projection, so the token dimension is the 1024-wide hidden state rather than the projected CLIP embedding. Renderings use the Matplotlib \texttt{Agg} backend with default line antialiasing; axes, ticks, and spines are removed and margins trimmed with plot limits $[-0.02, 1.02]$ on both axes, so the trace bundle nearly fills the canvas, which is then resized to $224{\times}224$. The renderer emits an RGB image in $[0,1]$; only CLIP's standard channel normalization is applied before the encoder, with no additional resize or crop. Deviation statistics use per-window means and standard deviations, so the anomalous and nearest-normal windows are never aligned timestep-by-timestep.

\begin{table}[!th]
\centering
\small
\setlength{\tabcolsep}{1pt}
\renewcommand{\arraystretch}{1.08}
\begin{tabular}{@{}p{0.42\columnwidth}p{0.50\columnwidth}@{}}
\toprule
Component & Value \\
\midrule
Window length / stride & $T{=}100$, $\delta{=}50$ \\
Rendering resolution & $224{\times}224$ RGB \\
Channel cap & $C_{\max}{=}96$ \\
Normalization &
\makecell[l]{Per-channel min--max from\\normal split; clipped to $[0,1]$} \\
Variable ordering &
\makecell[l]{Average-linkage clustering\\on $1-|\rho|$} \\
Render style &
\makecell[l]{Uniform dark-blue overlay;\\alpha $0.10$, line width $0.50$} \\
Encoder &
\makecell[l]{CLIP ViT-L/14\\} \\
Patch tokens / dim & $16{\times}16{=}256$ / 1024 \\
Memory bank & Full patch bank; no coreset \\
Search & Exact cosine kNN, $k{=}1$, chunked \\
Window pooling & Mean over anomaly map \\
Timestep score & Mean over overlapping windows \\
Stage-2 retrieval & CLS embedding, cosine \\
Shortlist size & Top 20 variables \\
VLM &
\makecell[l]{Qwen2.5-VL-32B; greedy\\decoding, temperature $0$} \\
Output protocol &
\makecell[l]{Constrained JSON; fallback\\valid-name extraction} \\
Hardware &
\makecell[l]{RTX 4090 for Stage 1;\\H100 for Stage 2} \\
Software &
\makecell[l]{Python 3.9.21; PyTorch 2.6.0;\\Transformers 4.57.6} \\
\bottomrule
\end{tabular}
\caption{Complete configuration of the final TRACE pipeline.}
\label{tab:supp_hparams}
\end{table}

\section{Efficiency Details}
\label{sec:supp_efficiency}
The memory footprint follows directly from the configuration: the largest TSB-AD-M signal has 50{,}000 normal reference steps, giving 999 windows at $T{=}100$, $\delta{=}50$; at 256 patch tokens of dimension 1024 in fp32 this is $999 \times 256 \times 1024 \times 4$ bytes $\approx 1.0$\,GB, the worst case across the benchmark. Reference construction (rendering plus encoding) completes in 2-4 minutes on an RTX4090, and batched Stage-1 scoring runs at 25--40\,ms per window, dominated by the exact kNN over the bank. Stage-2 adds a single VLM call of roughly 4-5\,s per detected anomaly on an H100 serving Qwen2.5-VL-32B; since it runs only on detections, its cost scales with the alarm rate rather than the series length. 

\begin{figure*}[!t]
\centering
\begin{minipage}{0.90\textwidth}
\begin{Verbatim}[
  fontsize=\scriptsize,
  breaklines=true,
  breakanywhere=true,
  breaksymbolleft={}
]
You are a cyber-physical security analyst examining the Secure Water Treatment (SWaT)
testbed. Identify the 5 valid sensor/actuator/control-variable names most likely responsible for the
anomaly. The root-cause feature is the variable whose behavior best explains the abnormal
window. Rank candidates using the provided visual and numeric evidence.

PLANT TOPOLOGY:
SWaT is a 6-stage water treatment plant. Each stage's output feeds the next:
  P1 (Raw water intake)  -> tanks T101,T102; LIT101, FIT101; actuators MV101, P101, P102
  P2 (Chemical dosing)   -> analyzers AIT201/202/203; FIT201; pumps P201-P206
  P3 (Ultrafiltration)   -> LIT301; FIT301; diff-pressure DPIT301; MV301-MV304, P301, P302
  P4 (Dechlorination)    -> LIT401; AIT401, AIT402; FIT401; UV401, P401-P404
  P5 (Reverse osmosis)   -> AIT501-AIT504; FIT501-FIT504; PIT501-PIT503; P501, P502
  P6 (Backwash/return)   -> FIT601; P601, P602, P603

NAMING CONVENTION:
  First digit = stage number. Prefix: FIT=flow, LIT=level, AIT=analyzer,
  DPIT=differential pressure, PIT=pressure, MV=motorized valve, P=pump, UV=UV unit.

EVIDENCE:
1. Anomalous TRACE trajectory rendering
2. Nearest-normal TRACE trajectory rendering
3. Feature-wise deviation statistics between anomalous and nearest-normal windows
4. Top-k ranked candidate variables

TOP-K CANDIDATE VARIABLES:
{top_k_variables}

FEATURE-WISE DEVIATION FROM NEAREST NORMAL:
{delta_table_json}

REASONING STEPS (do these silently, then output JSON):
  1. Identify features with the largest deviations from normal (use the standardized mean shift z_c and dispersion change delta_sigma_c)
  2. Check whether these deviations are coherent within a stage or process region.
  3. Rank the 5 most likely variables/components responsible for the anomaly based on deviation strength and visual
     evidence.

VALID SENSOR NAMES (use these exact strings only; do not invent or reformat names):
{sensor_list}

OUTPUT FORMAT (strict JSON, no markdown, no preamble):
{
  "reasoning_summary": "2-3 sentences noting the most strongly deviating features
  and which stage/region they fall in.",
  "top_5": ["sensor_1","sensor_2","sensor_3","sensor_4","sensor_5"]
}
Every name in top_5 MUST be copied exactly from the valid sensor list.
Output exactly 5 names, ranked most-to-least likely responsible.
\end{Verbatim}
\end{minipage}
\caption{Full-packet Stage-2 prompt for the SWaT configuration D run. The shortlist, deviation JSON, and valid-sensor list are filled separately for each attack.}
\label{fig:supp_prompt}
\end{figure*}

\section{Stage-2 Prompt Protocol}
\label{sec:supp_prompts}

\subsection{Full-Packet Prompt and Output Schema}
Figure~\ref{fig:supp_prompt} reproduces the full-packet prompt (configuration D) verbatim, with per-attack values shown as placeholders. It contains: the analyst task statement; a short description of the SWaT plant topology; an evidence declaration naming the four attachments (the anomalous and nearest-normal TRACE renderings, the feature-wise deviation statistics, and the top-$k$ candidate list); the shortlist and deviation table; the closed list of valid sensor names; and a strict JSON output schema requiring a short reasoning summary and exactly five ranked names copied from the valid list. Decoding is greedy (temperature~0). The MSDS prompt is identical up to the dataset description and valid-name list. The prompt also elicits a short reasoning summary; this rationale is returned for interpretability and is not scored, as the ground truth annotates responsible variables rather than explanations.

\subsection{Parsing and Fallback}
The parser accepts plain or code-fenced JSON and validates every name in \texttt{top\_5} against the valid sensor list. If JSON parsing fails, valid sensor names are extracted from the response text in order of appearance. In practice the constrained schema was reliable: across all reported SWaT runs, every one of the 32 responses parsed as
valid JSON and the text-extraction fallback was never invoked. The shortlist supplied to the prompt is ranked by the standardized deviation $z_c$, as in the main paper.

\subsection{Prompt Variants}
The numeric-only and visual-only configurations share the same scaffold, valid-name list, and output schema; only the evidence declaration changes (numeric-only: shortlist and deviation statistics, no images, ranking within the shortlist; visual-only: the two renderings only, no numeric table, ranking freely). The causal variant reframes the task from deviation ranking to identifying directly manipulated components, instructing the model to hypothesize which actuator manipulation, possibly upstream, would explain the observed cascade. Alone, the causal prompt is much weaker than the deviation-focused prompt (R@3 of 0.240, MRR 0.183), but it succeeds on a partially different set of attacks. 


\section{Rendering Gallery}

\label{sec:supp_gallery}
Figure~\ref{fig:supp_gallery} shows unmodified renderings exactly as the encoder receives them (224$\times$224, uniform overlay, no annotations), pairing each anomalous window with the nearest-normal window retrieved for it. SWaT is omitted here because the main paper already shows a SWaT pair. Columns are ordered left to right by how apparent the anomaly is to a human observer. In the MSDS pair the trajectory bundle changes shape outright; in the Environment pair a dense fan
appears on the right-hand axis where the normal bundle is flat. The lower rows are progressively harder: the Medical anomaly manifests mainly as a thickened, tilted bundle, and the Sensor pair differs chiefly in the number and spacing of the tall excursions rather than in overall layout.

All four anomalous windows were selected as the highest-scoring labeled window in their signal, where the score is the mean over the full patch anomaly map. That averaging is worth keeping in mind when reading the gallery: a genuine anomaly confined to a few variables moves the mean only slightly, so visual drama and detection score are only loosely coupled. This is the practical case for scoring these renderings with a frozen encoder rather than by inspection.
Patch-level comparison against a normal memory registers changes in bundle density and local geometry that survive at 224$\times$224 but sit below what an analyst would notice at a glance, while the same images remain human-readable when an explanation is required.

The gallery also illustrates how different the representation looks across systems: MSDS produces a sparse peaked bundle over ten variables, the Sensor signal a comb of tall excursions over twenty-five, and the low-dimensional Medical and Environment signals (two and three variables) reduce to a few dominant strands. The same frozen encoder and memory-bank scoring operate on all of them without adaptation.

\begin{figure*}[t]
\centering
\setlength{\tabcolsep}{3pt}
\renewcommand{\arraystretch}{0.9}
\begin{tabular}{@{}c c c c c@{}}
 & \small MSDS & \small Environment & \small Medical & \small Sensor \\
\rotatebox{90}{\small\ \ normal}
 & \includegraphics[width=0.22\textwidth]{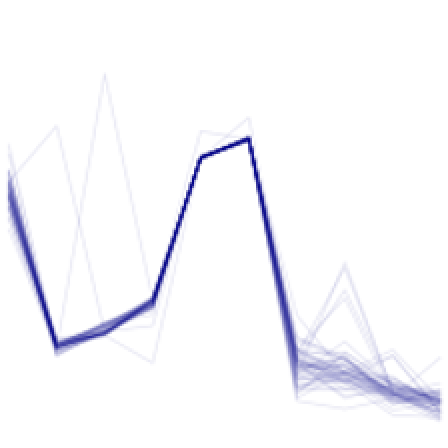}
 & \includegraphics[width=0.22\textwidth]{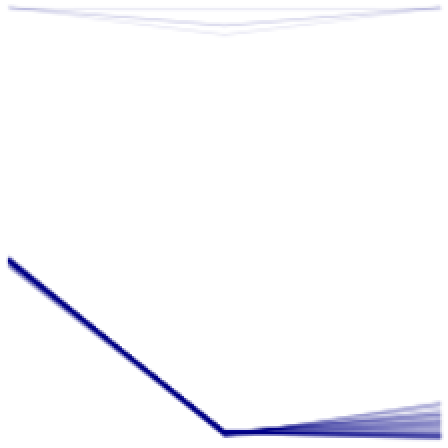}
 & \includegraphics[width=0.22\textwidth]{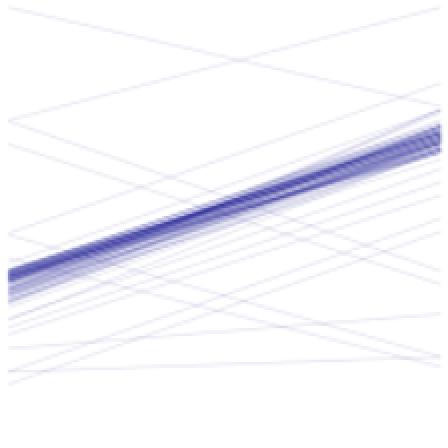}
 & \includegraphics[width=0.22\textwidth]{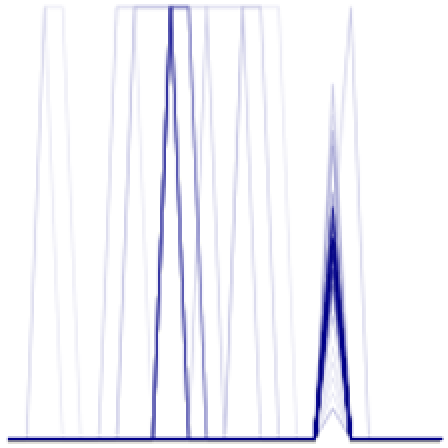} \\
\rotatebox{90}{\small\ anomalous}
 & \includegraphics[width=0.22\textwidth]{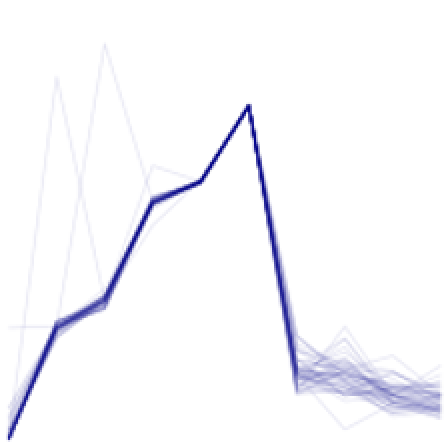}
 & \includegraphics[width=0.22\textwidth]{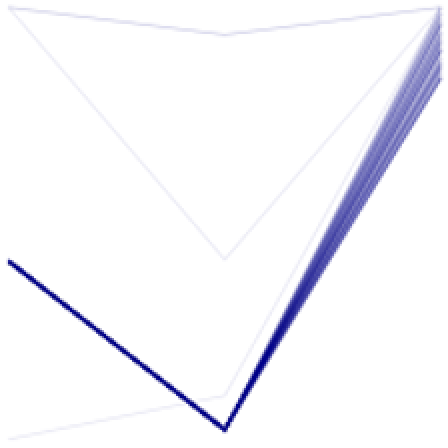}
 & \includegraphics[width=0.22\textwidth]{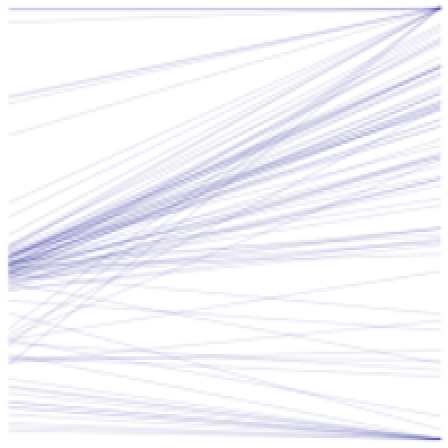}
 & \includegraphics[width=0.22\textwidth]{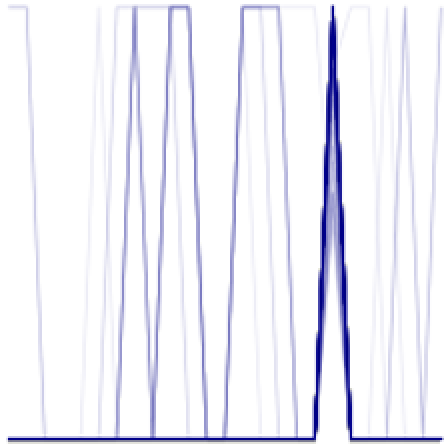} \\
\end{tabular}
\caption{Renderings as received by the encoder, paired with the nearest-normal window retrieved for each anomaly, ordered left to right from most to least visually apparent. MSDS (\texttt{mem.used} fault, 10 variables); Environment (\texttt{123\_TAO\_id\_8}, 3 variables); Medical (\texttt{099\_SVDB\_id\_16}, 2 variables); Sensor (\texttt{144\_SMAP\_id\_1}, 25 variables); $T{=}100$ unless noted. Windows are selected to illustrate the range of appearances across datasets, not sampled representatively; each anomalous window is the highest-scoring labeled window in its signal.}
\label{fig:supp_gallery}
\end{figure*}

\ifSubfilesClassLoaded{\clearpage\bibliography{aaai2027}}{}
\end{document}

\end{document}